\documentclass[letterpaper]{article} 
\usepackage{aaai2027}  
\usepackage[hyphens]{url}  
\usepackage{graphicx} 
\usepackage{natbib}  
\usepackage{caption} 
\usepackage{algorithm}
\usepackage{algorithmic}

\usepackage{newfloat}
\usepackage{listings}
\DeclareCaptionStyle{ruled}{labelfont=normalfont,labelsep=colon,strut=off} 
\floatstyle{ruled}
\newfloat{listing}{tb}{lst}{}
\floatname{listing}{Listing}

\usepackage{booktabs}

\title{Seek Before Fusion: Adaptive Thermal Retrieval for Unaligned RGB-T Salient Object Detection}
\author{
	Kunpeng Wang\textsuperscript{\rm 1},
	Shuo Zhang\textsuperscript{\rm 2}\thanks{Corresponding authors.},
	Qiao Lin Ye\textsuperscript{\rm 1}\footnotemark[1]
}
\affiliations{
	\textsuperscript{\rm 1}State Key Laboratory of Tree Genetics and Breeding, Co-Innovation Center for Sustainable Forestry in Southern China, College of Information Science and Technology \& Artificial Intelligence, Nanjing Forestry University, Nanjing, 210037, China\\
	\textsuperscript{\rm 2}School of Artificial Intelligence and Data Science, Shanghai Dianji University, Shanghai, 201306, China
	kp.wang@foxmail.com, 1042785279@qq.com, yqlcom@njfu.edu.cn
}

\usepackage{bibentry}
\usepackage{amssymb}
\usepackage{rotating}
\usepackage{multirow}
\usepackage{bigstrut}
\usepackage{booktabs}
\usepackage{xcolor}
\usepackage{colortbl}
\usepackage{amsmath}
\definecolor{myblue}{RGB}{222, 235, 247}

\begin{document}

\maketitle

\begin{abstract}
	Unaligned RGB-Thermal (RGB-T) salient object detection aims to integrate original visible and thermal infrared image pairs for accurate detection without manual registration. 
	Existing methods mainly follow a correspondence-centric paradigm, establishing modality correspondence through explicit geometric transformation or implicit feature correlation.
	Although alleviating spatial inconsistency, they rarely investigate the discriminative contribution of thermal cues beyond RGB representations, thus restricting the practical gains of multi-modal fusion.
	To address this issue, we introduce a seek-before-fusion paradigm that retrieves task-relevant thermal evidence and then injects it into the RGB modality.
	Nevertheless, identifying the thermal information that resolves saliency ambiguity for RGB features remains non-trivial.
	To this end, we propose an Adaptive Thermal Retrieval (ATR) framework consisting of two components: 
	1) a thermal support retrieval module, which retrieves saliency-relevant supports from the entire thermal token space under foreground-background semantic guidance distilled from RGB, thereby decoupling support acquisition from spatial correspondence;
	2) a support-guided enhancement module, which formulates support injection as a mixture of foreground, background, and null experts, factorized into an expert router inferred from RGB features and an injection router driven by the support discriminative contrast, allowing unreliable thermal cues to degrade smoothly to zero injection.
	In this way, ATR exploits task-relevant complementarity while suppressing interference from redundant or misleading thermal information.
	Extensive experiments on six representative benchmarks demonstrate the effectiveness of the proposed framework. 
	
\end{abstract}

\begin{links}
	\link{Code}{https://github.com/Angknpng/ATR}
\end{links}

\section{Introduction}
Salient object detection (SOD) aims to identify and segment the most visually appealing regions in a scene. It can offer generic object-level priors for a variety of vision tasks, such as medical analysis~\cite{hu2026pranet,zhao2025learning,zhao2026medical}, image editing~\cite{miangoleh2023realistic}, and embodied perception~\cite{park2025saliency}.
Since visible (i.e., RGB) images often degrade severely in low-light and cluttered scenarios~\cite{xu2026lightweight}, RGB-T SOD introduces the thermal infrared counterpart to provide complementary object structural cues  in such adverse conditions.

\begin{figure}[t]
	\centering
	\includegraphics[width=1\columnwidth]{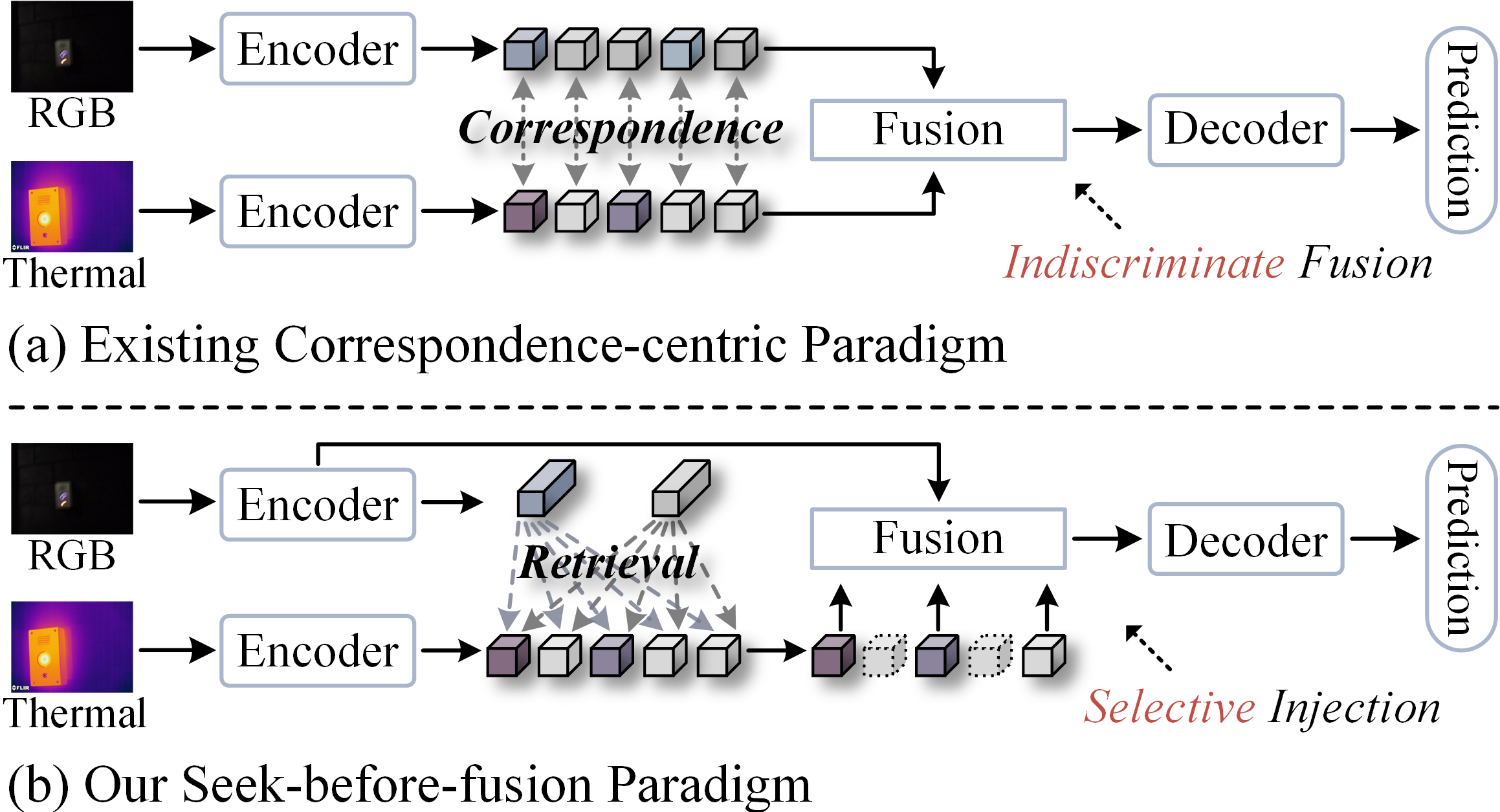}
	\caption{Paradigm comparison for unaligned RGB-T salient object detection. (a) Existing methods mainly establish cross-modal correspondence for fusion regardless of the discriminative contribution of thermal features. (b) Our method retrieves task-relevant thermal supports and selectively injects them into RGB to adaptively exploit beneficial information.}
\label{fig::motivation}
\end{figure}
Benefiting from previous well-aligned benchmarks~\cite{tu2019rgb,tu2022rgbt}, RGB-T SOD has progressed rapidly, evolving from dedicated fusion designs~\cite{cong2022does}, through Transformer-based global modeling~\cite{pang2023caver}, to recent unified multi-modal architectures~\cite{luo2024vscode,he2025samba}.
However, the modality alignment assumption is built on labor-intensive manual registration, which is difficult to guarantee in practice. 
Specifically, as visible and thermal infrared cameras exhibit inherent differences in field of view and resolution during data acquisition, the captured image pairs are inevitably unaligned~\cite{song2023modality,wang2024alignment}. 
In addition, directly transferring these aligned methods to this setting leads to clear performance degradation~\cite{wang2025alignment}, which motivates the recent study of unaligned RGB-T SOD, aiming at robust detection using original unaligned data.

\begin{figure}[t]
\centering
\includegraphics[width=1\columnwidth]{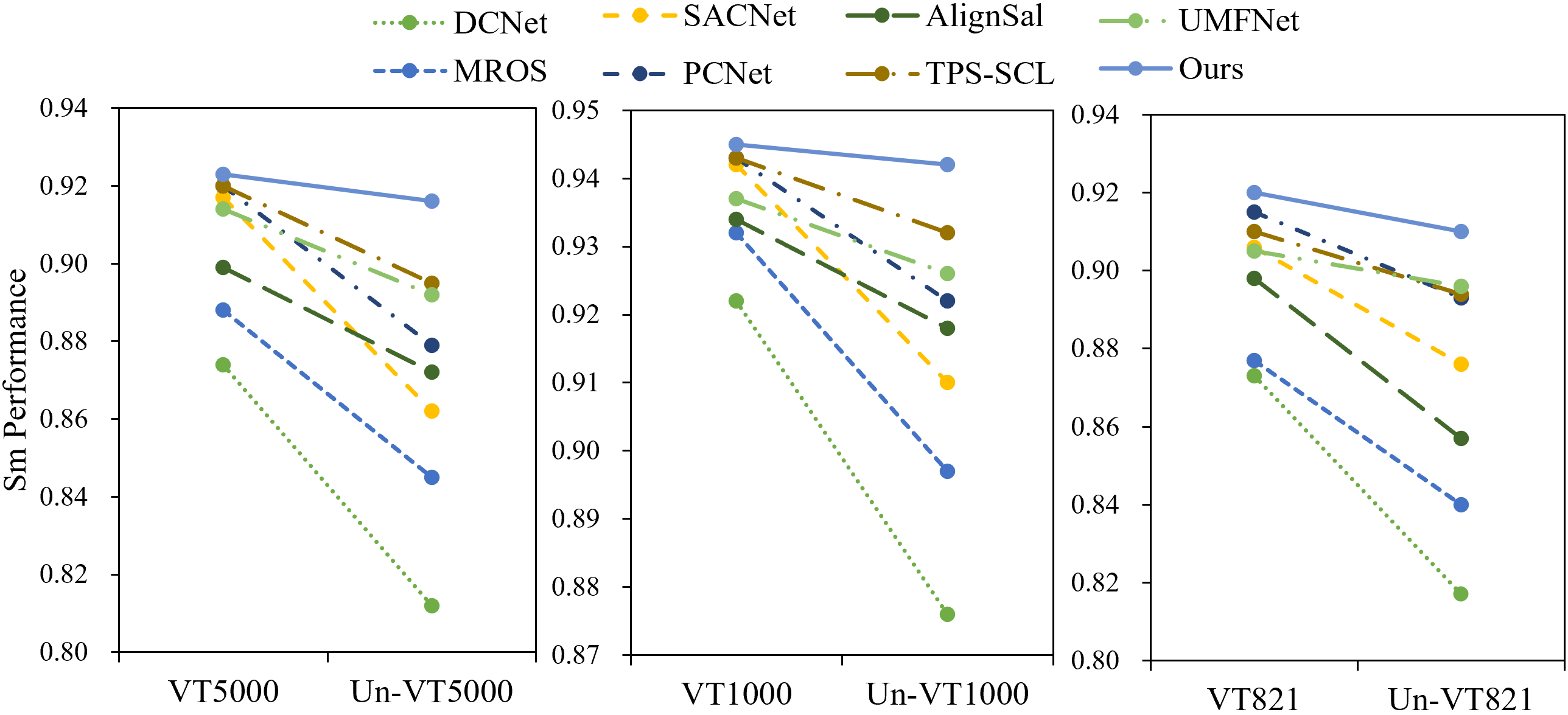}
\caption{Comparison of our ATR with advanced correspondence-centric methods on three unaligned (Un-VT) datasets and their aligned (VT) counterparts.}
\label{fig::fig2}
\end{figure}

Recent efforts on unaligned RGB-T SOD mainly follow a correspondence-centric paradigm, as illustrated in Fig.~\ref{fig::motivation}(a). The underlying principle is that effective fusion requires establishing the correspondence between modalities.
Along this line, implicit methods usually model feature correlations through local attention~\cite{wang2024alignment} or uncertainty perception~\cite{wang2026uncertainty}, allowing one modality to aggregate information from potentially related regions in the other modality. 
Since correlation modeling tends to deteriorate under large displacements~\cite{wang2025alignment}, explicit methods~\cite{tu2022weakly,hu2026breaking} further estimate geometric transformations to warp thermal features to the RGB coordinates. Although progressively alleviating spatial inconsistency, both approaches overlook whether the corresponded thermal content provides discriminative cues beyond the RGB representation. 
This is evidenced by the noticeable performance decline of correspondence-centric methods from aligned to unaligned settings in Fig.~\ref{fig::fig2}.

This observation raises a basic question: \emph{Instead of asking where the thermal correspondence lies, should fusion first explore which thermal information is worth integrating?}
In unaligned RGB-T SOD, thermal information may be beneficial, redundant, or even misleading. For example, thermal responses can highlight objects when RGB appearance is ambiguous, but may also emphasize background heat sources due to sensing limitations.
Therefore, blindly fusing all corresponded thermal features is suboptimal. 
A more principled solution should first seek task-relevant thermal evidence and then inject only the useful part into RGB representations. This leads to the proposal of the seek-before-fusion paradigm, as illustrated in Fig.~\ref{fig::motivation}(b).

To this end, we propose an Adaptive Thermal Retrieval (ATR) framework consisting of two key components. 
The Thermal Support Retrieval (TSR) module treats the entire thermal feature map as a search space. It first compresses the RGB representation into foreground and background semantic prototypes through prototype construction. These prototypes then query all thermal positions to retrieve foreground and background saliency supports. This design decouples support acquisition from spatial correspondence.
The Support-Guided Enhancement (SGE) module then regulates the integration of these supports for each RGB token. Specifically, SGE regards thermal injection as a mixture of foreground, background, and null experts. The foreground and background experts introduce saliency-specific evidence, whereas the null expert represents the zero injection and enables a smooth fallback when thermal cues are unreliable. 
The mixture process is factorized into an expert router inferred from RGB features to predict their requirement for different evidence, and an injection router driven by the discriminative contrast between support compatibility, activating thermal enhancement only when the retrieved evidence is informative.
In this way, ATR takes advantage of beneficial thermal complementarity while suppressing redundant or misleading cues.
Fig.~\ref{fig::fig2} also shows the overall superior performance and smooth decline of our model, suggesting both the effectiveness of thermal support retrieval and the necessity of selective injection.

The main contributions are summarized as follows:
\begin{itemize}
\item We introduce a novel seek-before-fusion paradigm for unaligned RGB-T SOD, which shifts the focus from correspondence modeling to the retrieval of task-relevant and discriminative thermal evidence.
\item We develop ATR with saliency-relevant thermal support retrieval and a factorized mixture of foreground, background, and null experts, enabling correspondence-free support acquisition and selective injection.
\item Extensive experiments on six representative benchmarks demonstrate that the proposed method effectively improves unaligned RGB-T SOD and suppresses interference from unreliable thermal information.
\end{itemize}

\section{Related Work}
\subsection{Unaligned RGB-T Salient Object Detection}
RGB-T Salient Object Detection (SOD) leverages thermal information as a complement to RGB images, facilitating object localization under low illumination and cluttered backgrounds. Early methods assume pixel-level registration between the two modalities and focus on designing fusion strategies over spatially corresponding features \cite{liu2021swinnet, zhou2023lsnet}. In fact, practical acquisition platforms rarely deliver perfectly registered pairs. Consequently, recent benchmarks have introduced the unaligned setting in natural \cite{wang2024alignment, wang2025alignment} and remote sensing scenes \cite{song2023modality}. Existing solutions to address the misalignment generally fall into two categories. Explicit methods estimate geometric transformations to align the thermal stream prior to fusion, ranging from affine compensation \cite{tu2022weakly} and learnable offsets \cite{song2023modality} to homography estimation \cite{wang2025alignment} and thin-plate warping \cite{hu2026breaking}. In contrast, implicit methods absorb spatial offsets directly within the feature space, through techniques such as asymmetric window attention \cite{wang2024alignment}, Fourier filtering \cite{lyu2025efficient}, and uncertainty modeling \cite{wang2026uncertainty}. 
However, these methods primarily optimize cross-modal correspondence without explicitly evaluating the discriminative role of the correlated thermal information. 
Differently, our method seeks saliency-relevant thermal supports and regulates their injection into each RGB token according to RGB demand and thermal contribution.

\begin{figure*}[t]
\centering
\includegraphics[width=1\textwidth]{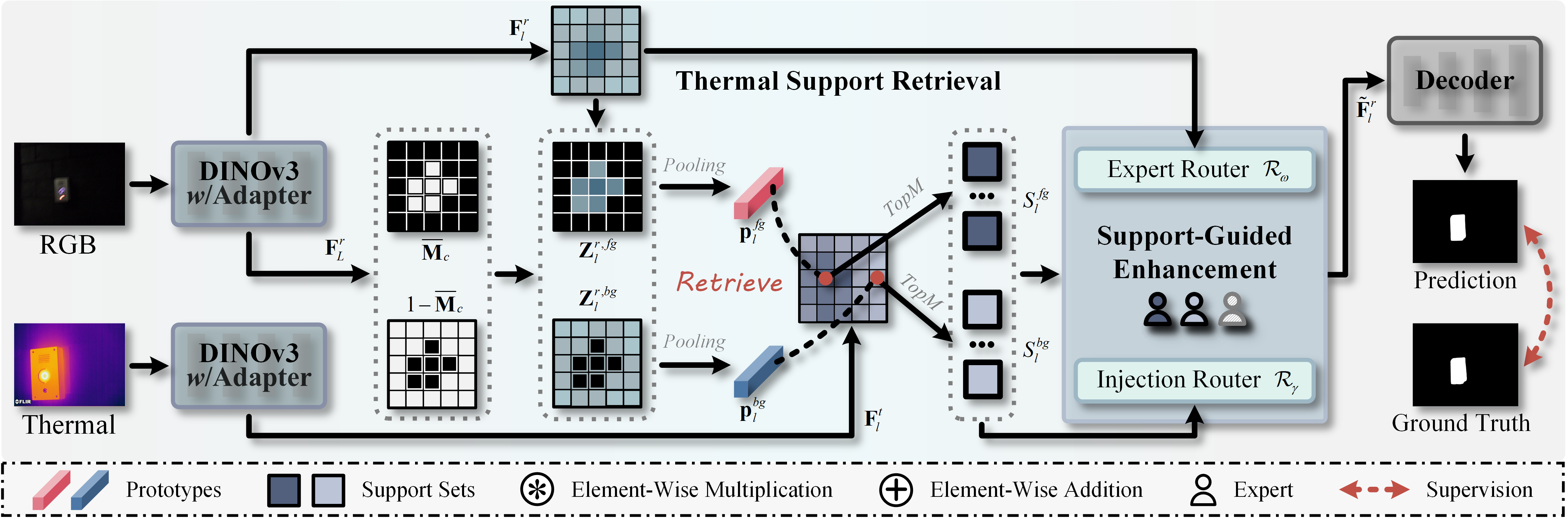}
\caption{
Overview of the proposed ATR framework. The Thermal Support Retrieval (TSR) module constructs foreground and background prototypes from RGB features and uses them to retrieve top-$M$ support sets from the entire thermal token space. The Support-Guided Enhancement (SGE) module formulates token-wise thermal injection as a mixture of foreground, background, and null experts. The expert router determines the relative foreground-background assignment $\omega$, while the injection router estimates the overall injection confidence $\gamma$ from the foreground-background support compatibility contrast.
}
\label{fig::framework}
\end{figure*}
\subsection{Retrieval-based Feature Enhancement}
Retrieval mechanisms identify and aggregate relevant content by matching queries against a search space based on feature similarity. Several methods construct dense image-level queries to extract representations from a feature memory bank. For instance, video object segmentation models query historical frames to retrieve temporal features \cite{cheng2022xmem, yang2022decoupling}, while employing constrained memory structures to guarantee the purity of the extracted representations \cite{zhou2024rmem}.
Moreover, retrieval-augmented recognition extends the memory structure to external databases, thereby facilitating long-tail classification \cite{long2022retrieval} and open-vocabulary detection \cite{kim2024retrieval}.
Other methods compress semantic information into compact queries to aggregate dense features, as in query-based segmentation that encodes image features into learnable object queries \cite{cheng2022masked, li2023mask}, and dense query-support affinity matrices designed to transfer annotations between images \cite{shi2022dense}.
In these approaches, retrieval fundamentally decouples feature aggregation from spatial correspondence, a property well suited to the unaligned RGB-T SOD setting. 
Despite these advances, existing methods typically fuse retrieved features indiscriminately and lack adequate reliability assessment. Therefore, we adapt the retrieval mechanism to the unaligned setting and introduce a dynamic feature enhancement strategy.

\section{Methodology}
In this paper, we propose Adaptive Thermal Retrieval (ATR), a seek-before-fusion framework for unaligned RGB-T salient object detection. Rather than focusing on establishing cross-modal correspondence, ATR first identifies task-relevant thermal supports and then selectively exploits them to enhance RGB representations, thus suppressing interference from redundant or misleading thermal cues.

\subsection{Overall Framework}
Given RGB and thermal inputs, the frozen DINOv3~\cite{simeoni2025dinov3} encoder equipped with learnable bottleneck adapters~\cite{houlsby2019parameter} extracts token representations $\{\mathbf F_l^m\}_{l=1}^{L}$ from $L$ selected Transformer layers, where $\mathbf F_l^m\in\mathbb R^{N\times C}$ for $m\in\{r,t\}$, and $N$ and $C$ denote the numbers of patch tokens and feature channels, respectively. We denote $\mathbf f_{l,i}^{m}$ for the $i$-th token of $\mathbf F_l^{m}$ for both modalities. 

As illustrated in Fig.~\ref{fig::framework}, ATR consists of a Thermal Support Retrieval (TSR) module and a Support-Guided Enhancement (SGE) module. TSR compresses the foreground and background semantics of RGB features into two prototypes, and uses them to retrieve task-relevant supports from the entire thermal feature map. SGE subsequently adapts these thermal supports to individual RGB tokens by determining both the required support type and the corresponding injection strength. The enhanced multi-level RGB features are finally aggregated for saliency prediction.

\subsection{Thermal Support Retrieval (TSR)}
TSR aims to acquire saliency-relevant thermal evidence without relying on spatial correspondence. Instead of independently querying thermal features with every RGB token, it summarizes the foreground-background semantics of RGB into two compact prototypes and uses them as semantic queries over the entire thermal token space.

\textbf{Coarse RGB Saliency Prior.}
We first derive a coarse saliency prior from the highest-level RGB representation:
\begin{equation}
\mathbf M_c=\sigma\big(h_c(\mathbf F_L^{r})\big),
\qquad
\overline{\mathbf M}_c=\operatorname{sg}(\mathbf M_c),
\label{eq:coarse_prior}
\end{equation}
where $h_c(\cdot)$ is a lightweight prediction head, $\sigma(\cdot)$ denotes the sigmoid function, and $\operatorname{sg}(\cdot)$ denotes stop-gradient. The prior $\mathbf M_c$ is independently supervised to maintain meaningful saliency semantics, while its detached counterpart $\overline{\mathbf M}_c$ prevents gradients from subsequent retrieval and enhancement from reshaping the prior into a configuration convenient for fusion. It further provides soft foreground and background weights for prototype construction.

\textbf{Foreground-Background Prototype Construction.}
For each feature level $l$, RGB and thermal tokens are first projected into a shared retrieval space:
\begin{equation}
\mathbf z_{l,i}^{m}
=
\operatorname{Norm}
\left(
\phi_l(\mathbf f_{l,i}^{m})
\right),
\qquad
m\in\{r,t\},
\label{eq:retrieval_projection}
\end{equation}
where $\phi_l(\cdot)$ is a learnable linear projection shared by the two modalities at the same level, and $\operatorname{Norm}(\cdot)$ denotes $\ell_2$ normalization. Collecting all projected tokens gives
$\mathbf Z_l^{m}=[\mathbf z_{l,1}^{m},\ldots,\mathbf z_{l,N}^{m}]^{\top}\in\mathbb R^{N\times D}$, where $D$ denotes the retrieval dimension. 
With the detached prior, we define the foreground and background weights as
$q_i^{fg}=\overline M_{c,i}$ and
$q_i^{bg}=1-\overline M_{c,i}$, respectively.
The corresponding semantic prototypes are obtained through normalized weighted pooling:
\begin{equation}
\mathbf p_l^{c}
=
\operatorname{Norm}
\left(
\frac{
\sum_{i=1}^{N}
q_i^{c}\mathbf z_{l,i}^{r}
}{
\sum_{i=1}^{N}q_i^{c}+\epsilon
}
\right),
\qquad
c\in\{fg,bg\},
\label{eq:prototypes}
\end{equation}
where $\epsilon$ ensures numerical stability. The foreground prototype summarizes representations associated with potentially salient regions, whereas the background prototype captures their contextual counterpart.


\textbf{Global Thermal Support Acquisition.}
Given the foreground and background prototypes, we compute their cosine similarities with all thermal tokens in the shared retrieval space and retain the most compatible ones:
\begin{equation}
a_{l,j}^{c}
=
\left\langle
\mathbf p_l^{c},
\mathbf z_{l,j}^{t}
\right\rangle,
\qquad
\mathcal I_l^{c}
=
\operatorname{TopM}_{j}
\left(
a_{l,j}^{c}
\right),
\label{eq:support_retrieval}
\end{equation}
where $a_{l,j}^{c}$ denotes the prototype-to-token similarity score, and $\mathcal I_l^{c}$ contains the indices of the $M$ highest-scoring thermal tokens.
Using the selected indices, we gather the corresponding thermal features from $\mathbf F_l^{t}$ to form the support set:
\begin{equation}
\mathcal S_l^{c}
=
\left\{
\mathbf f_{l,j}^{t}
\mid
j\in\mathcal I_l^{c}
\right\}.
\label{eq:support_set}
\end{equation}
Since prototypes are computed without location and the search covers the entire thermal map, support acquisition is driven by saliency relevance rather than spatial relationships, making it applicable under substantial misalignment.
%

\begin{figure}[t]
\centering
\includegraphics[width=1\columnwidth]{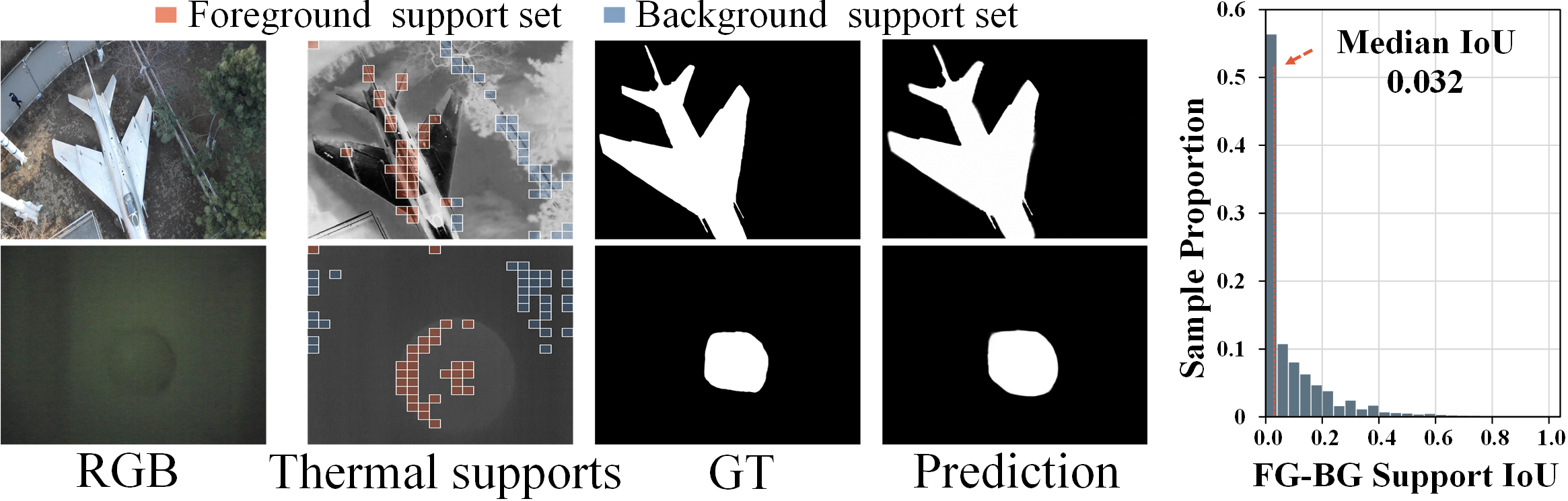}
\caption{
Visualization of thermal support acquisition.
\textbf{Left:} The retrieved foreground and background support sets with the resulting predictions.
\textbf{Right:} IoU distribution between the two sets across six unaligned benchmarks, and the median IoU of 0.032 shows that the two sets are nearly disjoint.
}
\label{fig::TSR_sup}
\end{figure}
Fig.~\ref{fig::TSR_sup} further illustrates the support acquisition of TSR. The colored boxes in the thermal images denote the foreground and background support sets retrieved by the corresponding semantic prototypes. In the first row, despite a noticeable cross-modal displacement, the foreground supports fall on the shifted object rather than on the region co-located with the RGB positions. Meanwhile, the background supports are drawn from adjacent non-salient yet critical regions (e.g., object boundaries), providing contrastive context for foreground-background separation. In the second row, although the RGB modality is severely degraded by low illumination, the foreground supports still concentrate on the thermal salient object and remain clearly separated from the background supports. 
Both examples illustrate that TSR can acquire saliency-relevant thermal evidence without relying on spatial correspondence, thereby supporting accurate predictions.
Beyond individual samples, the two support sets retrieved at the deepest fusion level remain nearly disjoint across all six unaligned benchmarks, with a median overlap of $0.032$, indicating that the two prototypes capture complementary rather than redundant evidence.

\begin{figure}[t]
\centering
\includegraphics[width=1\columnwidth]{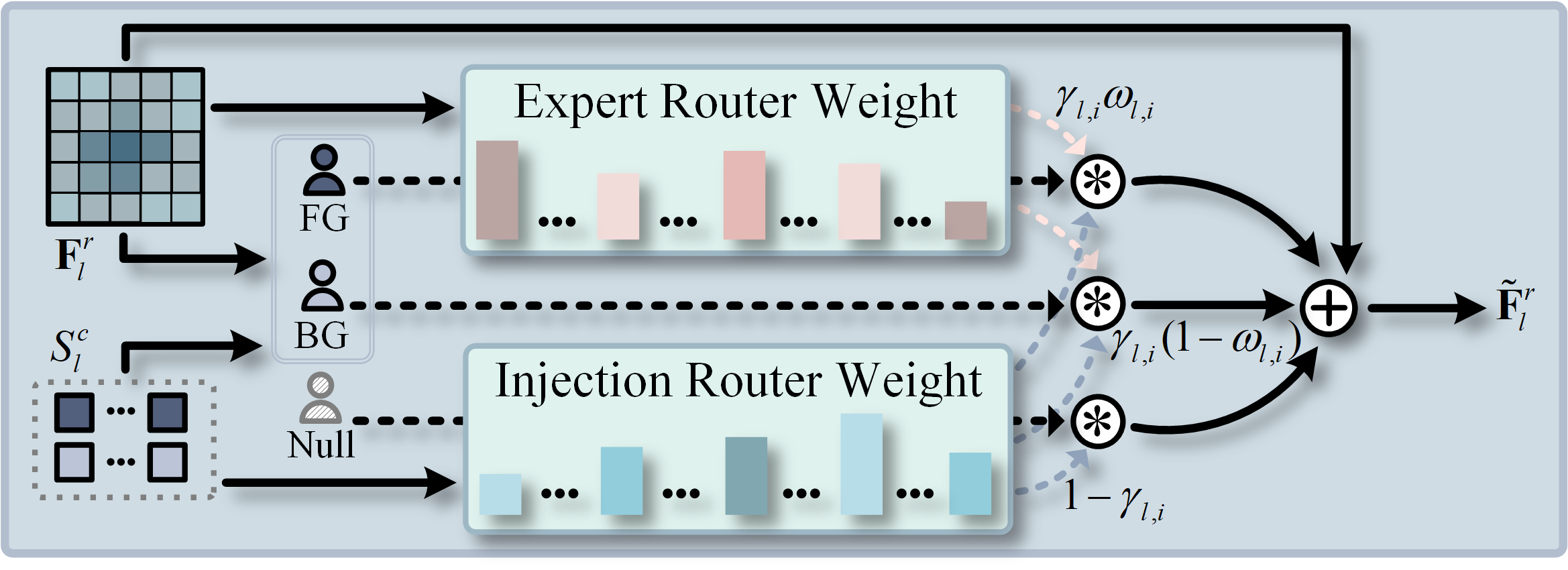}
\caption{Details of the proposed SGE. The foreground (fg) and background (bg) experts aggregate token-specific supports, while the null expert represents zero injection. The expert router predicts the foreground-background assignment $\omega$, and the injection router estimates the injection confidence $\gamma$ from the support compatibility contrast, yielding the three mixture weights $\gamma\omega$, $\gamma(1-\omega)$, and $1-\gamma$.}
\label{fig::SGE}
\end{figure}
\subsection{Support-Guided Enhancement (SGE)}
The support sets constructed by TSR provide a global pool of thermal evidence, but individual RGB tokens may require different support types and benefit from them to different extents. To adapt the shared support pool to token-wise requirements, SGE performs specific support aggregation within a factorized mixture-of-experts architecture.

As illustrated in Fig.~\ref{fig::SGE}, SGE comprises foreground, background, and null experts, denoted by $\mathbf e_{l,i}^{fg}$, $\mathbf e_{l,i}^{bg}$, and $\mathbf e_{l,i}^{null}$, respectively. The foreground and background experts aggregate type-specific thermal supports, whereas the null expert preserves the original RGB representation through zero injection. 
Rather than predicting the three expert weights jointly, SGE factorizes the routing process into an expert router that estimates the relative demand for foreground versus background evidence, and an injection router that controls the overall contribution of thermal information.

\textbf{Support Expert Construction.}
For each RGB token $\mathbf f_{l,i}^{r}$, the foreground and background experts first retain the $K$ most compatible members from their respective support sets:
\begin{equation}
\rho_{l,ij}^{c}
=
\left\langle
\mathbf z_{l,i}^{r},
\mathbf z_{l,j}^{t}
\right\rangle,
\quad
j \in {\cal I}_l^c,
\quad
\mathcal N_{l,i}^{c}
=
\operatorname{TopK}_{j}
(\rho_{l,ij}^{c}),
\label{eq:token_topk}
\end{equation}
where $c\in\{fg,bg\}$, $\rho_{l,ij}^{c}$ measures the token-to-support compatibility, and $\mathcal N_{l,i}^{c}$ contains the retained support indices.


Then, the foreground and background experts aggregate the supports through sparse multi-head cross-attention (MHA), while the null expert is instantiated as a zero vector to represent the absence of thermal injection:
\begin{equation}
\mathbf e_{l,i}^{c}
=
\operatorname{MHA}
\left(
\mathbf f_{l,i}^{r},
\{
\mathbf f_{l,j}^{t}
\mid
j\in\mathcal N_{l,i}^{c}
\}
\right),
\qquad
\mathbf e_{l,i}^{null}
=
\mathbf 0,
\label{eq:support_experts}
\end{equation}
where the RGB token serves as the query, while the selected thermal supports provide keys and values. The foreground and background experts share their attention projections but operate on different support sets, so that their specialization arises from the semantic source of the aggregated evidence. 
In contrast, the null expert contributes no thermal content and preserves the original RGB representation.

In parallel with expert aggregation, we summarize the compatibility of each support set with the current RGB token by averaging the similarities of its selected members:
\begin{equation}
\bar{\rho}_{l,i}^{c}
=
\frac{1}{K}
\sum_{j\in\mathcal N_{l,i}^{c}}
\rho_{l,ij}^{c}.
\label{eq:token_affinity}
\end{equation}
In this way, $\mathbf e_{l,i}^{c}$ encodes the thermal evidence provided by each expert, whereas $\bar{\rho}_{l,i}^{c}$ provides the corresponding compatibility evidence for the factorized routing described below.

\textbf{Factorized Expert Routing.}
Directly predicting the three expert weights with a single router can couple two distinct factors: the type of evidence required by the RGB token and the utility of the retrieved thermal supports. To address this issue, we factorize the routing process into an expert router $\mathcal R_{\omega}$ and an injection router $\mathcal R_{\gamma}$:
\begin{equation}
\omega_{l,i}
=
\mathcal R_{\omega}
\left(
\operatorname{LN}(\mathbf f_{l,i}^{r})
\right),
\qquad
\gamma_{l,i}
=
\mathcal R_{\gamma}
\left(
\bar{\rho}_{l,i}^{fg}
-
\bar{\rho}_{l,i}^{bg}
\right),
\label{eq:routers}
\end{equation}
where $\operatorname{LN}(\cdot)$ denotes layer normalization, and both routers are implemented using lightweight MLPs followed by sigmoid activation. The expert router derives $\omega_{l,i}$ solely from the RGB representation to estimate the relative demand for foreground and background evidence. Moreover, the injection router is conditioned only on the contrast between foreground and background support compatibility, which exposes their relative discriminability for the current RGB token and is mapped to an injection confidence $\gamma_{l,i}$.

As depicted in Fig.~\ref{fig::SGE}, the two routing variables are combined to obtain the three expert weights:
\begin{equation}
(w_{l,i}^{fg}, w_{l,i}^{bg}, w_{l,i}^{null})
=
\bigl(
\gamma_{l,i}\omega_{l,i},
\gamma_{l,i}(1-\omega_{l,i}),
1-\gamma_{l,i}
\bigr).
\label{eq:expert_weights}
\end{equation}
Specifically, the expert router distributes the injected content between the foreground and background experts through $\omega_{l,i}$, whereas the injection router allocates the total mixture weight between thermal enhancement and the null expert through $\gamma_{l,i}$. The resulting weights are non-negative and sum to $1$.

Consequently, SGE combines the expert outputs and injects the resulting thermal evidence into the RGB token:
\begin{equation}
\widetilde{\mathbf f}_{l,i}^{r}
=
\mathbf f_{l,i}^{r}
+
\mathbf W_o
\sum_{c\in\mathcal C}
w_{l,i}^{c}\mathbf e_{l,i}^{c},
\qquad
\mathcal C=\{fg,bg,null\},
\label{eq:enhancement}
\end{equation}
where $\mathbf W_o$ is the output projection. 
We initialize $\mathbf W_o$ to zero, making SGE an identity mapping at the beginning of training and thereby stabilizing optimization. Notably, when $\gamma_{l,i}$ approaches zero, the null expert dominates and the original RGB token is preserved. Otherwise, thermal enhancement is activated, with $\omega_{l,i}$ controlling the relative contributions of the foreground and background experts. In this way, SGE independently regulates the type and amount of thermal evidence injected into each RGB token. Collecting all enhanced tokens yields $\widetilde{\mathbf F}_l^{r}$ for subsequent saliency prediction.

\subsection{Prediction and Optimization}
The enhanced multi-level features are projected into a shared channel space and progressively aggregated by a DPT-style~\cite{ranftl2021vision} decoder $\mathcal D(\cdot)$. 
The final saliency prediction is formulated as:
\begin{equation}
\widehat{\mathbf Y}
=
\sigma
\left(
\mathcal D
(
\{\widetilde{\mathbf F}_l^{r}\}_{l=1}^{L}
)
\right).
\label{eq:prediction}
\end{equation}
Following previous works~\cite{wu2021mobilesal,liu2025language}, we adopt a saliency loss $\mathcal L_{\mathrm{sal}}$ consisting of a binary cross-entropy loss and a Dice loss, to supervise both the final prediction and the coarse RGB prediction:
\begin{equation}
\mathcal L
=
\mathcal L_{\mathrm{sal}}(\widehat{\mathbf Y},\mathbf G)
+
\lambda
\mathcal L_{\mathrm{sal}}(\mathbf M_c,\mathbf G),
\label{eq:total_loss}
\end{equation}
where $\mathbf G$ denotes the ground-truth mask and $\lambda$ is set to $0.5$.

\section{Experiments}

\subsection{Datasets and Evaluation Metrics}

\textbf{Datasets.}
For a comprehensive evaluation, our experiments are conducted on six unaligned datasets, including UVT20K (10,000 training samples, 10,000 test samples)~\cite{wang2025alignment} and UVT2000 (2,000 test samples)~\cite{wang2024alignment} captured in natural scenes, UAV2400 (1,200 test samples)~\cite{song2023modality} recorded from aerial perspectives, and Un-VT5000 (2,500 test samples), Un-VT1000 (1,000 test samples), and Un-VT821 (821 test samples)~\cite{tu2022weakly} generated from their respective aligned benchmarks via random affine transformations. As the setup in prior work~\cite{wang2025alignment}, we employ the training set of UVT20K for training, with all remaining samples used for testing.


\textbf{Evaluation Metrics.}
We adopt four widely used metrics to assess all models,
including structure-measure $S_m$ ~\cite{fan2017structure}, weighted F-measure $F_m$~\cite{margolin2014evaluate}, enhanced-alignment measure $E_m$~\cite{fan2018enhanced}, and mean absolute error ($MAE$)~\cite{borji2015salient}. 

\subsection{Implementation Details}

We implement ATR in PyTorch using the pretrained DINOv3-B~\cite{simeoni2025dinov3} backbone, and extract features from the 3rd, 6th, 9th, and 12th Transformer blocks. 
The retrieval dimension is set to 256, with $M$ of 32 foreground and background supports, $K$ of 8 token-specific supports. 
All images are resized to $384\times384$. We train the model for 150 epochs using AdamW optimizer~\cite{loshchilovdecoupled} with an initial learning rate of $2\times10^{-4}$, weight decay of $1\times10^{-4}$, and a linear-warmup cosine schedule. The total batch size is 40 on two NVIDIA RTX A6000 GPUs.

\subsection{Comparison with State-of-the-Art Methods}
\begin{table*}[t]
\centering
\resizebox{1\textwidth}{!}{
\Huge
\renewcommand{\arraystretch}{1.15}
\begin{tabular}{c|c|c|cccc|cccc|cccc|cccc|cccc|cccc}
\toprule[3pt]
\multicolumn{2}{c|}{\multirow{2}[4]{*}{Method}} & \#Train.   & \multicolumn{4}{c|}{UVT20K}   & \multicolumn{4}{c|}{UVT2000}  & \multicolumn{4}{c|}{UAV2400}  & \multicolumn{4}{c|}{Un-VT5000} & \multicolumn{4}{c|}{Un-VT1000} & \multicolumn{4}{c}{Un-VT821} \bigstrut\\
\cline{4-27}    \multicolumn{2}{c|}{} & (M)$~\downarrow$     & $S_m$$\uparrow$     & $F_m$$\uparrow$    & $E_m$$\uparrow$  & $MAE$$\downarrow$   & $S_m$$\uparrow$     & $F_m$$\uparrow$    & $E_m$$\uparrow$  & $MAE$$\downarrow$   & $S_m$$\uparrow$     & $F_m$$\uparrow$    & $E_m$$\uparrow$  & $MAE$$\downarrow$   & $S_m$$\uparrow$     & $F_m$$\uparrow$    & $E_m$$\uparrow$  & $MAE$$\downarrow$   & $S_m$$\uparrow$     & $F_m$$\uparrow$    & $E_m$$\uparrow$  & $MAE$$\downarrow$   & $S_m$$\uparrow$     & $F_m$$\uparrow$    & $E_m$$\uparrow$  & $MAE$$\downarrow$    \bigstrut\\
\hline
\multirow{4}[2]{*}{\begin{sideways}Aligned\end{sideways}} & CAVER & 55.79 & .858 & .777 & .877 & .051 & .791 & .616 & .786 & .055 & .498 & .107 & .633 & .070 & .849 & .777 & .892 & .053 & .903 & .865 & .917 & .034 & .846 & .787 & .890 & .065 \bigstrut[t]\\
& ConTriNet & 35.07 & .859 & .790 & .890 & .047 & .811 & .654 & .824 & .036 & .506 & .108 & .656 & .058 & .827 & .759 & .889 & .049 & .872 & .832 & .913 & .041 & .838 & .771 & .891 & .046 \\
& VSCode & 74.72 & .880 & .809 & .893 & .042 & .804 & .638 & .799 & .048 & .506 & .125 & .659 & .061 & .890 & .840 & .929 & .034 & \underline{.934} & .911 & .945 & .020 & .893 & .843 & .926 & .032 \\
& Samba & 54.94 & .886 & .825 & .896 & .041 & .826 & .684 & .826 & .041 & .501 & .120 & .637 & .073 & \underline{.895} & .852 & .930 & .031 & .931 & .911 & .944 & .021 & \underline{.898} & .854 & .928 & .032 \bigstrut[b]\\
\hline
\multirow{8}[4]{*}{\begin{sideways}Unaligned\end{sideways}} & DCNet & \textbf{24.06} & .808 & .715 & .853 & .057 & .767 & .588 & .808 & .037 & .499 & .087 & .506 & .066 & .812 & .737 & .879 & .051 & .876 & .839 & .912 & .038 & .817 & .738 & .869 & .051 \bigstrut[t]\\
& MROS & 90.43 & .845 & .763 & .877 & .049 & .781 & .608 & .792 & .048 & .498 & .092 & .628 & .062 & .845 & .776 & .905 & .045 & .897 & .862 & .921 & .032 & .840 & .768 & .886 & .050 \\
& SACNet & 327.65 & .852 & .750 & .836 & .041 & .795 & .616 & .792 & .044 & \underline{.509} & .125 & .647 & .059 & .862 & .799 & .916 & .036 & .910 & .874 & .924 & .024 & .876 & .810 & .916 & .032 \\
& AlignSal & \underline{27.20} & .877 & .814 & .897 & .041 & .821 & .678 & .836 & .040 & .506 & .118 & \underline{.685} & \textbf{.056} & .872 & .817 & .917 & .041 & .918 & .891 & .932 & .028 & .857 & .803 & .889 & .067 \\
& PCNet & 321.46 & .872 & .809 & .897 & .038 & .819 & .679 & \underline{.851} & \underline{.034} & .508 & .120 & .672 & \underline{.057} & .879 & .839 & .936 & .031 & .922 & .904 & .947 & .021 & .893 & .854 & \underline{.936} & \underline{.027} \\
& TPS-SCL & 311.01 & \underline{.888} & .834 & \underline{.905} & \underline{.035} & .831 & .697 & .841 & .037 & \underline{.509} & \underline{.129} & .657 & .060 & \underline{.895} & \underline{.861} & \underline{.942} & \underline{.028} & .932 & \underline{.918} & \underline{.950} & \underline{.018} & .894 & .852 & .932 & \underline{.027} \\
& UMFNet & 189.82 & \underline{.888} & \underline{.839} & .903 & .037 & \underline{.834} & \underline{.709} & .850 & .036 & .507 & .116 & .649 & \underline{.057} & .892 & .860 & .934 & .029 & .925 & .911 & .945 & .022 & .896 & \underline{.862} & .934 & .028 \bigstrut[b]\\
\cline{2-27}          & ATR & 27.39 & \textbf{.900} & \textbf{.852} & \textbf{.910} & \textbf{.033} & \textbf{.851} & \textbf{.730} & \textbf{.857} & \textbf{.031} & \textbf{.517} & \textbf{.142} & \textbf{.695} & \textbf{.056} & \textbf{.916} & \textbf{.892} & \textbf{.952} & \textbf{.023} & \textbf{.942} & \textbf{.931} & \textbf{.955} & \textbf{.015} & \textbf{.910} & \textbf{.882} & \textbf{.945} & \textbf{.023} \bigstrut\\
\bottomrule[3pt]
\end{tabular}%
}
\caption{Quantitative comparison on six unaligned RGB-T SOD benchmarks. 
``\#Train.'' denotes trainable parameters (M).
``$\uparrow$ / $\downarrow$'' indicates that higher/lower values are better. 
The best and second-best results are marked in \textbf{bold} and \underline{underlined}, respectively.}
\label{tab:sota}%
\end{table*}%

\begin{figure}[t]
\centering
\includegraphics[width=1\columnwidth]{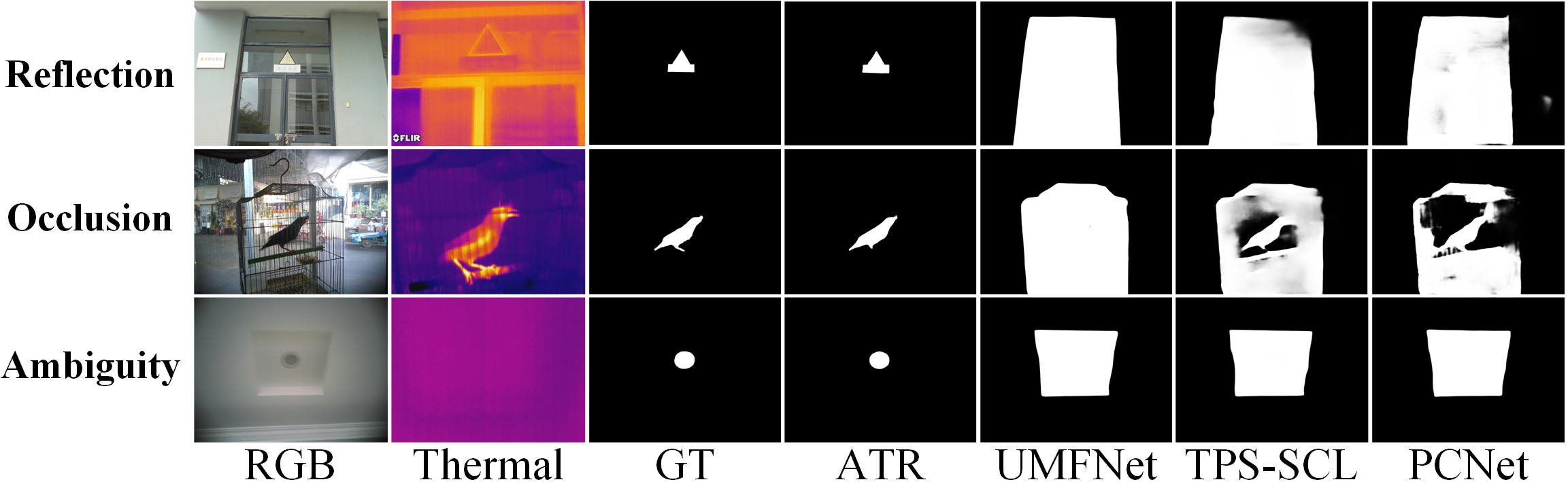}
\caption{Visual comparison in challenging unaligned cases.}
\label{fig::Qualitative}
\end{figure}
To ensure a thorough analysis, we compare ATR with 11 advanced RGB-T SOD methods, including four  representative aligned methods (i.e., CAVER~\cite{pang2023caver}, ConTriNet~\cite{tang2024divide}, VSCode~\cite{luo2024vscode}, and Samba~\cite{he2025samba}) and seven latest unaligned methods (i.e., DCNet~\cite{tu2022weakly}, MROS~\cite{song2023modality}, SACNet~\cite{wang2024alignment}, AlignSal~\cite{lyu2025efficient}, PCNet~\cite{wang2025alignment}, TPS-SCL~\cite{hu2026breaking}, and UMFNet~\cite{wang2026uncertainty}). All results are derived from official repositories or reproduced with default parameters.

As shown in Table~\ref{tab:sota}, ATR achieves superior performance across all six benchmarks.
In specific, on the naturally captured UVT20K and UVT2000 datasets, ATR surpasses the two competitive methods TPS-SCL and UMFNet by an average of 4.4\% and 4.3\% over eight metrics.
On the UAV2400 dataset, scores for all methods are relatively low due to the significant domain gap from aerial scenarios, yet ATR still maintains the optimal position and outperforms the tailored methods (i.e., MROS and AlignSal).
On the remaining weakly aligned datasets, although alignment-based methods remain competitive, ATR still keeps the advantage, improving $F_m$ over the second-best results by 3.1, 1.3, and 2.0 percentage points on Un-VT5000, Un-VT1000, and Un-VT821, respectively.
These improvements are mainly due to the proposed seek-before-fusion paradigm, which selects discriminative thermal cues based on RGB requirements, making it less affected by the domain gap and the misalignment variation.
In addition, ATR achieves these results with 27.39M trainable parameters over a frozen DINOv3-B (85.67M) backbone, indicating its practicality and efficiency.

Fig.~\ref{fig::Qualitative} further compares ATR with recent advanced methods on three representative challenges. Under reflection and occlusion, the RGB appearance is misleading, and the compared methods spread saliency over the interfering structures, whereas ATR retrieves discriminative thermal evidence and localizes the actual objects, suggesting that support retrieval remains reliable without spatial correspondence. Under ambiguity, the object is difficult to distinguish in RGB and exhibits a weak response in the thermal modality. ATR still separates it out while avoiding uninformative thermal content, showing that support-guided enhancement exploits thermal cues only when they are discriminative and degrades smoothly otherwise. These results are consistent with the quantitative gains in Table~\ref{tab:sota}.

\subsection{Ablation Study}
We conduct ablation studies with all variants using the same settings as the full model, unless otherwise specified.

\textbf{Effectiveness of Key Components.}
\begin{table}[t]
\centering
\resizebox{1\columnwidth}{!}{
\small
\renewcommand{\arraystretch}{0.75}
\begin{tabular}{l|ccc|ccc}
\toprule[1.0pt]
\multirow{2}[4]{*}{Variant} & \multicolumn{3}{c|}{UVT20K} & \multicolumn{3}{c}{UVT2000} \bigstrut\\
\cline{2-7}         & $S_m$$\uparrow$     & $F_m$$\uparrow$    & $E_m$$\uparrow$  & $S_m$$\uparrow$     & $F_m$$\uparrow$    & $E_m$$\uparrow$ \bigstrut\\
\hline
RGB only & .865  & .807  & .878  & .811  & .677  & .809  \bigstrut[t]\\
Add fusion & .871  & .818  & .882  & .815  & .682  & .813  \\
Add w/ guidance & .873  & .819  & .886  & .816  & .682  & .819  \bigstrut[b]\\
\hline
w/o TSR & .881  & .826  & .893  & .827  & .695  & .824  \bigstrut[t]\\
w/o SGE & .885  & .831  & .894  & .833  & .708  & .833  \bigstrut[b]\\
\hline
ATR (Swin-B) & .893  & .843  & .909  & .841  & .715  & .852  \bigstrut[t]\\
ATR  & \textbf{.900} & \textbf{.852} & \textbf{.910} & \textbf{.851} & \textbf{.730} & \textbf{.857} \bigstrut[b]\\
\bottomrule[1.0pt]
\end{tabular}%
}
\caption{Ablation study on key components of ATR. ``w/'' and ``w/o'' indicate with and without a specific configuration.}
\label{tab:ablation_components}
\end{table}
We first assess the overall framework in Table~\ref{tab:ablation_components}. Compared with the RGB only baseline, the 'Add fusion' variant brings limited gains of 1.4\% and 0.7\% in $F_m$, since misaligned thermal responses rarely fall on the corresponding RGB positions and behave more like noise under direct summation. Further attaching the coarse prior supervision in the 'Add w/ guidance' variant changes $F_m$ by at most 0.1\%, indicating that the auxiliary supervision itself contributes little and serves only as a fair control for the subsequent comparison. In contrast, the full model improves this supervised variant by 4.0\% and 7.0\% in $F_m$ and by 3.1\% and 4.3\% in $S_m$. Since the two configurations differ only in the fusion mechanism, this margin can be attributed to the seek-before-fusion design rather than the extra supervision. We then remove each module individually. Without TSR, the model no longer searches for relevant tokens and instead aggregates the entire thermal feature map, lowering $F_m$ by 3.9\% and $S_m$ by 2.5\% on average, since much of the injected content is simply irrelevant to the salient object. Without SGE, all retrieved supports are injected at full strength, and $F_m$ drops by 2.7\% on average, since unreliable supports enter together with reliable ones. In short, TSR determines the sources of useful evidence, while SGE determines the amount of evidence to be injected, and removing either one leads to clear deterioration. Moreover, we examine the dependence on the pretrained representation by replacing the adapted DINOv3-B with a fully fine-tuned Swin-B, a backbone widely adopted by existing unaligned methods~\cite{wang2026uncertainty,hu2026breaking}. This variant still surpasses all competing methods in Table~\ref{tab:sota}, demonstrating that the proposed paradigm generalizes across backbones rather than relying on a specific pretrained representation, while the default configuration remains more accurate with far fewer trainable parameters.

\textbf{Analysis on Thermal Support Retrieval.}
\begin{table}[t]
\centering
\resizebox{1\columnwidth}{!}{
\Huge
\renewcommand{\arraystretch}{1.1}
\begin{tabular}{l|cc|ccc|ccc}
\toprule[2.5pt]
\multirow{2}{*}{Variant} & \multirow{2}{*}{Prototypes} & \multirow{2}{*}{\# Sets} & \multicolumn{3}{c|}{UVT20K} & \multicolumn{3}{c}{UVT2000} \\
\cline{4-9}
& & & $S_m\uparrow$ & $F_m\uparrow$ & $E_m\uparrow$ & $S_m\uparrow$ & $F_m\uparrow$ & $E_m\uparrow$ \\
\hline
Global & - & 1 & .883 & .833 & .896 & .831 & .701 & .831 \\
Fg only & Fg & 1 & .888 & .838 & .902 & .838 & .709 & .839 \\
Shared & Fg, Bg & 1 & .895 & .847 & .906 & .844 & .721 & .848 \\
\hline
ATR (Full) & Fg, Bg & 2 & \textbf{.900} & \textbf{.852} & \textbf{.910} & \textbf{.851} & \textbf{.730} & \textbf{.857} \\
\bottomrule[2.7pt]
\end{tabular}
}
\caption{Ablation study on thermal support retrieval designs. Fg and Bg are foreground and background prototypes, and `\# Sets'' denotes the number of retrieved support sets.}
\label{tab:ablation_tsr1}
\end{table}
Table~\ref{tab:ablation_tsr1} analyzes the necessity of the dual-prototype decoupled retrieval. The 'Global' variant performs worst on all three metrics, since averaging salient and non-salient semantics blurs the retrieval target and the returned supports hardly carry a consistent evidence type. The 'Fg only' variant anchors the search on potentially salient semantics and raises $F_m$ by 0.6\% and 1.1\%, and the 'Shared' variant further introduces the background prototype and brings additional gains of 1.1\% and 1.7\%, validating that background evidence provides contrastive context rather than redundancy. This is mainly because the background supports in unaligned scenes usually fall on boundaries and heat source regions, which subsequently serve as references for judging foreground evidence during routing. 
Keeping the two support sets separate in the full model achieves the best results across all metrics. Once the two sets are merged as in the 'Shared' variant, both experts attend the same mixed set, the two types of evidence become indistinguishable, and their contrast will no longer be measured. Overall, the consistent incremental improvement confirms that each ingredient of the retrieval is necessary, and the nearly disjoint support distributions in Fig.~\ref{fig::TSR_sup} provide complementary behavioral evidence.

\textbf{Analysis on Support-Guided Enhancement.}
\begin{table}[t]
\centering
\resizebox{1\columnwidth}{!}{
\Large
\renewcommand{\arraystretch}{1}
\begin{tabular}{l|ccc|ccc|cc}
\toprule[1.7pt]
\multirow{2}{*}{Variant} & \multicolumn{3}{c|}{UVT20K} & \multicolumn{3}{c|}{UVT2000} & \multirow{2}{*}{$\gamma^{fg}$} & \multirow{2}{*}{$\gamma^{bg}$} \\
\cline{2-7}
& $S_m$$\uparrow$     & $F_m$$\uparrow$    & $E_m$$\uparrow$  & $S_m$$\uparrow$     & $F_m$$\uparrow$    & $E_m$$\uparrow$ & & \\
\hline
\multicolumn{9}{l}{\textit{Experts}} \\
\hline
Fg expert only ($\omega \equiv 1$) & .891 & .842 & .904 & .840 & .716 & .845 & -- & -- \\
Bg expert only ($\omega \equiv 0$) & .872 & .816 & .885 & .821 & .691 & .823 & -- & -- \\
w/o null ($\gamma \equiv 1$) & .893 & .844 & .905 & .843 & .719 & .847 & -- & -- \\
\hline
\multicolumn{9}{l}{\textit{Routing}} \\
\hline
Softmax three-way & .890 & .838 & .901 & .839 & .713 & .843 & .63 & .59 \\
$\gamma$ on total $\bar{\rho}^{fg}{+}\,\bar{\rho}^{bg}$ & .897 & .848 & .908 & .847 & .725 & .852 & .77 & .68 \\
$\gamma$ on RGB only & .894 & .844 & .905 & .845 & .720 & .848 & .74 & .54 \\
ATR ($\gamma$ on contrast) & \textbf{.900} & \textbf{.852} & \textbf{.910} & \textbf{.851} & \textbf{.730} & \textbf{.857} & .81 & .16 \\
\bottomrule[1.7pt]
\end{tabular}
}
\caption{Ablation study on support-guided enhancement. $\gamma^{fg}$ and $\gamma^{bg}$ report the mean injection confidence within the foreground and background regions.}
\label{tab:ablation_sge}
\end{table}
Table~\ref{tab:ablation_sge} examines the expert formulation and the routing signal. For the expert group, the 'Bg expert only' variant separately causes the largest degradation of 4.2\% and 5.3\% in $F_m$, as contextual evidence cannot substitute for object evidence in saliency prediction. The 'Fg expert only' variant remains inferior to the full mixture, showing that the two evidence types are complementary and neither suffices individually. The 'w/o null' variant forces every token to absorb thermal content regardless of its reliability and consistently degrades all three metrics, verifying that the zero injection is a necessary expert rather than a trivial placeholder. For the routing group, the accuracy gaps are moderate, but the routers behave differently during injection. With $\gamma$ conditioned on the total compatibility, $\gamma^{bg}$ rises to 0.68, since background heat sources match both support sets well and the router misinterprets such overall compatibility as utility, assigning them high injection confidence. The 'Softmax three-way' router couples evidence type and reliability within a single prediction and performs poorly, aligning with the motivation of the factorized design. 
With $\gamma$ conditioned on the contrast, $\gamma^{bg}$ is suppressed to 0.16 while $\gamma^{fg}$ stays at 0.81. For instance, a background token matches both sets almost equally, so its contrast approaches zero and its injection confidence stays low. In this way, high background matchability no longer misleads the router but instead serves as a cue to prevent injection, and this selective behavior confirms that the discriminative contrast is the key to reliable thermal exploitation.

\section{Conclusion}
In this paper, we present ATR, a seek-before-fusion framework for unaligned RGB-T salient object detection. Instead of pursuing cross-modal correspondence, ATR concentrates on identifying discriminative thermal evidence and regulating its integration. Specifically, the thermal support retrieval module condenses RGB semantics into foreground and background prototypes and retrieves saliency supports from the entire thermal feature map without relying on spatial correspondence. The support-guided enhancement module then injects the retrieved supports through a mixture of foreground, background, and null experts. The injection confidence is estimated from the contrast between foreground and background support compatibilities, allowing unreliable thermal cues to degrade smoothly to zero injection while suppressing interference from background heat sources. Extensive experiments on six unaligned benchmarks demonstrate that ATR achieves superior performance with substantially fewer trainable parameters. In this way, the proposed seek-before-fusion paradigm is expected to benefit other multi-modal dense prediction tasks with spatially unaligned inputs.

\section{Acknowledgments}
This work was supported in part by the National Natural Science Foundation of China (Grant No. 62606308), and the Research Start-up Funds for the Shuishan Faculty of Nanjing Forestry University (Grant No. 163070227), and the Young Elite Scientists Sponsorship Program by CAST.

\bibliography{aaai2027}


\end{document}